\documentclass[10pt,twocolumn,letterpaper]{article}

\usepackage[pagenumbers]{cvpr} 

\definecolor{cvprblue}{rgb}{0.21,0.49,0.74}
\usepackage[pagebackref,breaklinks,colorlinks,allcolors=cvprblue]{hyperref}

\title{MotionCast: Motion Forecasting for Dynamic Memory in Real-Time World Models}

\author{
Zhiyuan Zhang$^{1*}$,\quad
Wangguandong Zheng$^{2*}$,\quad
Yansong Qu$^{3}$,\quad
Quanjian Song$^{3}$,\\[0.2em]
Zesong Yang$^{4}$,\quad
Anbang Wang$^{5}$,\quad
Yuhao Liu$^{1}$,\quad
Jing Liao$^{1\dagger}$\\[0.5em]
$^{1}$City University of Hong Kong\hspace{1.2em}
$^{2}$Southeast University\hspace{1.2em}
$^{3}$Xiamen University\\[0.15em]
$^{4}$Zhejiang University\hspace{1.2em}
$^{5}$The Hong Kong University of Science and Technology\\[0.4em]
{\normalsize \url{https://bestzzhang.github.io/MotionCast/}}
}

\begin{document}

\twocolumn[{%
\renewcommand\twocolumn[1][]{#1}%
\maketitle
    \begin{center}
        \centering
        \captionsetup{type=figure}
        \includegraphics[width=1.0\textwidth]{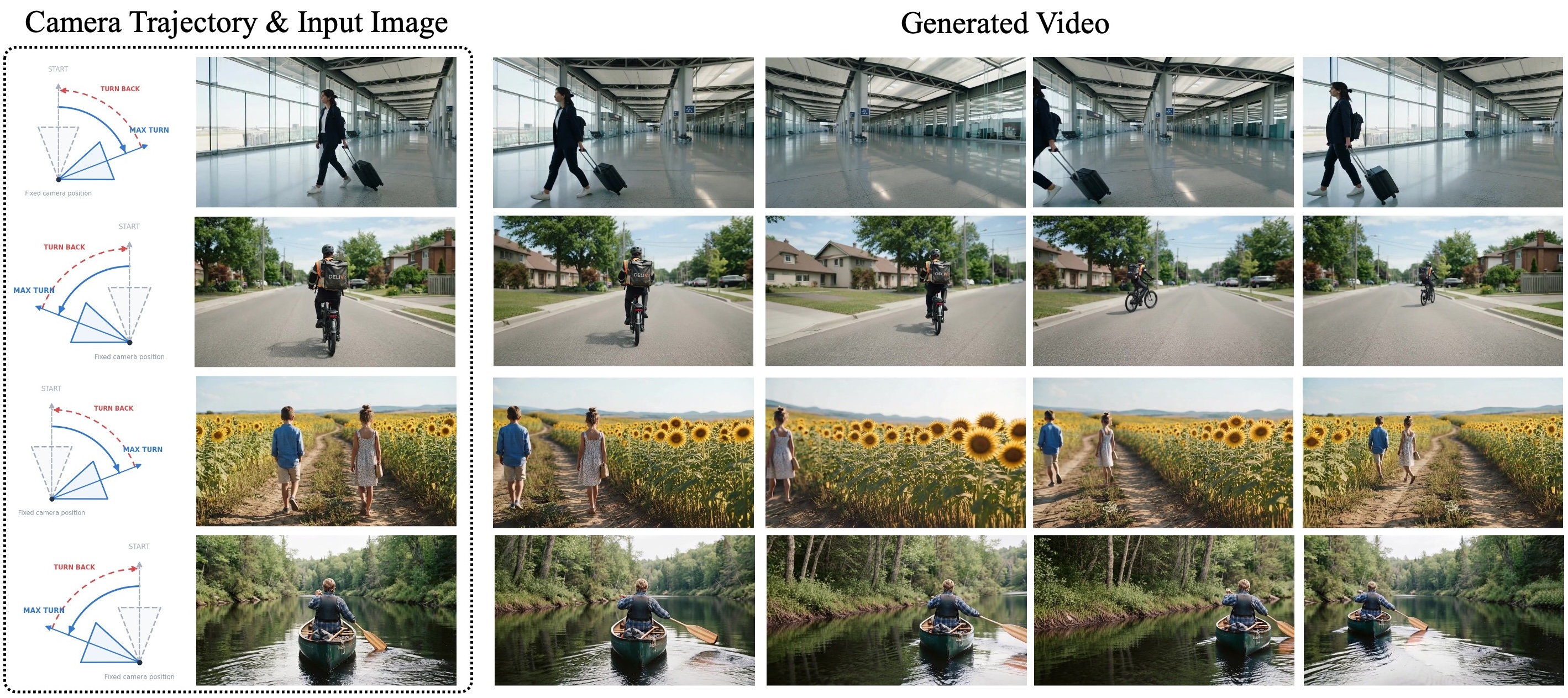}
        \captionof{figure}{
        Examples synthesized by MotionCast. It maintains scene and object consistency over streaming generation,
including cases where dynamic subjects leave and re-enter the view.
        }
        \label{fig:teaser}
    \end{center}%
}]
{\NoHyper\let\thefootnote\relax\footnotetext{$^{*}$Equal contribution.\quad $^{\dagger}$Corresponding author.}\endNoHyper}
\begin{abstract}
Long-horizon world generation requires models to both preserve past observations and reason about how the world evolves over time. Existing memory mechanisms are effective for recalling static scenes, but are less suited to dynamic entities whose future states must be inferred before historical information can be reused. We propose \textbf{MotionCast}, a unified \emph{plan--retrieve--generate} framework that explicitly couples future-state prediction with memory retrieval. MotionCast jointly models RGB videos and instance-level track maps, predicting
future trajectories with only a single denoising step as a lightweight motion
plan, which is then used to retrieve and align relevant historical appearance
for subsequent RGB generation. Trajectory-Guided Dynamic Memory uses the predicted motion to retrieve and place historical object appearance alongside camera-aligned scene memory. We further distill MotionCast into a causal few-step streaming generator for efficient interactive generation. Experiments demonstrate improved long-term consistency in both scene recall and dynamic evolution, while preserving these advantages under real-time streaming generation.
\end{abstract}

\section{Introduction}

Recent advances in video generation have enabled increasingly long, efficient, and controllable generation, pushing video models toward interactive world models that continuously synthesize future observations from an initial image under camera or user control~\cite{lingbot-world, qian2026matrix,sun2025worldplay}. Such models must generate successive video chunks in a causal streaming manner while maintaining a persistent world state throughout long-term exploration. A central challenge is therefore memory, which involves both static scenes and dynamic entities. When the camera leaves and later revisits a previously observed region, its geometry, appearance, and fine-grained details should remain consistent. When a dynamic object leaves the field of view and later reappears, however, the model must infer where it may have moved while unobserved and recover its identity and appearance from earlier views. Streaming world modeling thus requires remembering what the world looked like and reasoning about how the world evolves without waiting to generate an entire sequence at once.

Existing long-horizon video and world models address memory primarily by preserving historical frames or KV caches and allowing the current generation to attend to them~\cite{hong2025relic,oshima2025worldpack,wu2025pack,yi2026worldkv,tu2026stream,meng2026tethercache}. Such implicit memory establishes long-range connections through attention but leaves the model to determine which historical information corresponds to the current state. Recent methods have also introduced geometry-aware memory mechanisms, using reconstructed scene representations or correspondence-aware latent features to retrieve and align past observations~\cite{li2025vmem,wang2025evoworld,wang2026latent,huang2025memory,wang2026anchorweave,yu2026mosaicmem}. These representations improve static scene recall under camera revisits, yet dynamic memory poses a different challenge. Static content can largely be aligned through camera motion, whereas an out-of-view object may continue moving before it reappears. When the object moves into a previously empty region, camera-aligned historical patches can provide a strong background cue at its new location, suppressing its generation. Reusing historical appearance therefore requires predicting the object's future location and placing its appearance there.

Existing approaches to persistent dynamics either infer future states implicitly from historical features~\cite{chen2026out}, rely on restricted motion transitions~\cite{lillemark2026flow}, or introduce external planning or simulation systems that are less suitable for real-time applications~\cite{duan2026liveworld,wang2026worlddirector}. To couple motion planning with appearance retrieval in a streaming setting, we propose MotionCast, a unified plan--retrieve--generate framework. {\color{black} MotionCast uses a LoRA adapter for joint RGB and track-map prediction during planning, grounding trajectory planning in the visual scene being predicted.} During inference, it jointly predicts provisional RGB frames and future trajectories in a single denoising step, retaining the trajectories as an explicit motion plan. This plan guides the retrieval and placement of historical appearance before subsequent RGB generation, allowing planning and generation to share the same model.

Building on this motion plan, MotionCast aligns historical appearance with the target view for both static content and moving entities. Static patches are projected using camera poses and depth, while object patches are placed according to predicted trajectories. For each instance, MotionCast retrieves its appearance from the historical frame where it occupies the largest image area and uses the predicted target track map to determine its future location and scale. The corresponding RGB patch is resized, encoded, and placed over the projected static patches at the target location. The combined patches provide visual guidance for both the background and moving subjects, linking past observations to predicted future states for generation.

To make trajectory-guided memory practical for interactive generation, {\color{black} we distill the RGB generation backbone into a causal few-step streaming generator and reuse the joint LoRA adapter learned during teacher forcing for planning.} We first initialize causal autoregressive generation through teacher-forcing~\cite{zhu2026causalforcing}, then train with self-gradient forcing~\cite{zhuang2026self} incorporating distribution matching distillation~\cite{yin2024one}. At inference, the model conditions each new chunk on its own generated history and updates memory online. Experiments show that MotionCast (see Fig.~\ref{fig:teaser}) improves long-term consistency in both scene revisitation and dynamic evolution during streaming generation.

Our contributions are summarized as follows:
\begin{itemize}
    \item We propose MotionCast, a unified plan--retrieve--generate framework that jointly predicts RGB frames and instance-level trajectories to plan subject motion within the video generator in a single denoising step.

    \item We introduce Trajectory-Guided Dynamic Memory, which retrieves historical subject appearance and places it according to predicted trajectories, combining motion planning with appearance guidance for video generation.

    \item We bring this framework to causal few-step streaming generation and evaluate its world-generation capabilities, with ablations demonstrating the role of joint planning in reliable subject re-entry.
\end{itemize}

\section{Related Work}

\subsection{Memory for Long-Horizon Video Generation}

Long-horizon video generation requires preserving visual information beyond the local generation context. Existing approaches mainly address this challenge through \emph{retrieval}, \emph{compression}, or \emph{explicit spatial memory}. Retrieval-based methods reuse historical frames or latents according to viewpoint overlap or learned similarity~\cite{xiao2026worldmem,yu2025context,sun2025worldplay,nam2026worldcam}, while compact-memory approaches summarize long histories into selected tokens, latent states, or KV caches to reduce computation~\cite{hong2025relic,oshima2025worldpack,wu2025pack,zhang2025tinyhistory,yi2025deep,yi2026worldkv,tu2026stream,meng2026tethercache}. Learned memory mechanisms further extract or encode task-relevant history into fixed-size representations~\cite{yu2026memlearner,wei2026geometry,king2026echo}.

A complementary line of work introduces geometry-aware memory to explicitly align past observations with the current view. These methods organize history using surfels, 3D reconstructions, depth-lifted latent features, geometric anchors, or correspondence-aware latent memories~\cite{li2025vmem,wang2025evoworld,wang2026latent,huang2025memory,wang2026anchorweave,zhang2026worldstereo,chen2026robust,ma2026closing,yu2026mosaicmem,qian2026matrix}. Such representations substantially improve scene consistency under camera revisits. However, most existing memory mechanisms are primarily designed for \emph{static scene recall}: geometry can determine where previously observed content should reappear, but does not specify how an unobserved dynamic object evolves before returning. In contrast, our method explicitly predicts the future trajectories of dynamic objects and uses them to retrieve and place instance-level historical appearance in the target view.

\subsection{Persistent Dynamics in Video World Models}

Recent work has begun to model dynamic entities that persist outside the current view. HyDRA retrieves compressed historical tokens to preserve moving subjects~\cite{chen2026out}, but future object states are still inferred implicitly through attention rather than explicit trajectories. FloWM evolves a structured latent world state through flow-equivariant transitions driven by camera and object motion~\cite{lillemark2026flow}; this geometric formulation is effective for predictable motion but less suited to complex non-rigid or semantic dynamics. LiveWorld reconstructs a static 3D scene and uses virtual monitors to independently evolve out-of-view dynamic entities~\cite{duan2026liveworld}, at the cost of a relatively heavy multi-stage perception, simulation, and rendering pipeline. WorldDirector uses an external LLM to plan 3D object trajectories before video generation~\cite{wang2026worlddirector}, introducing additional planning overhead that limits real-time generation.

In contrast, MotionCast predicts instance-level future trajectories by the video model itself and uses them to explicitly retrieve and place historical appearance in real-time.



\section{Method}

\begin{figure*}[t]
    \centering
    \includegraphics[width=1.0\textwidth]{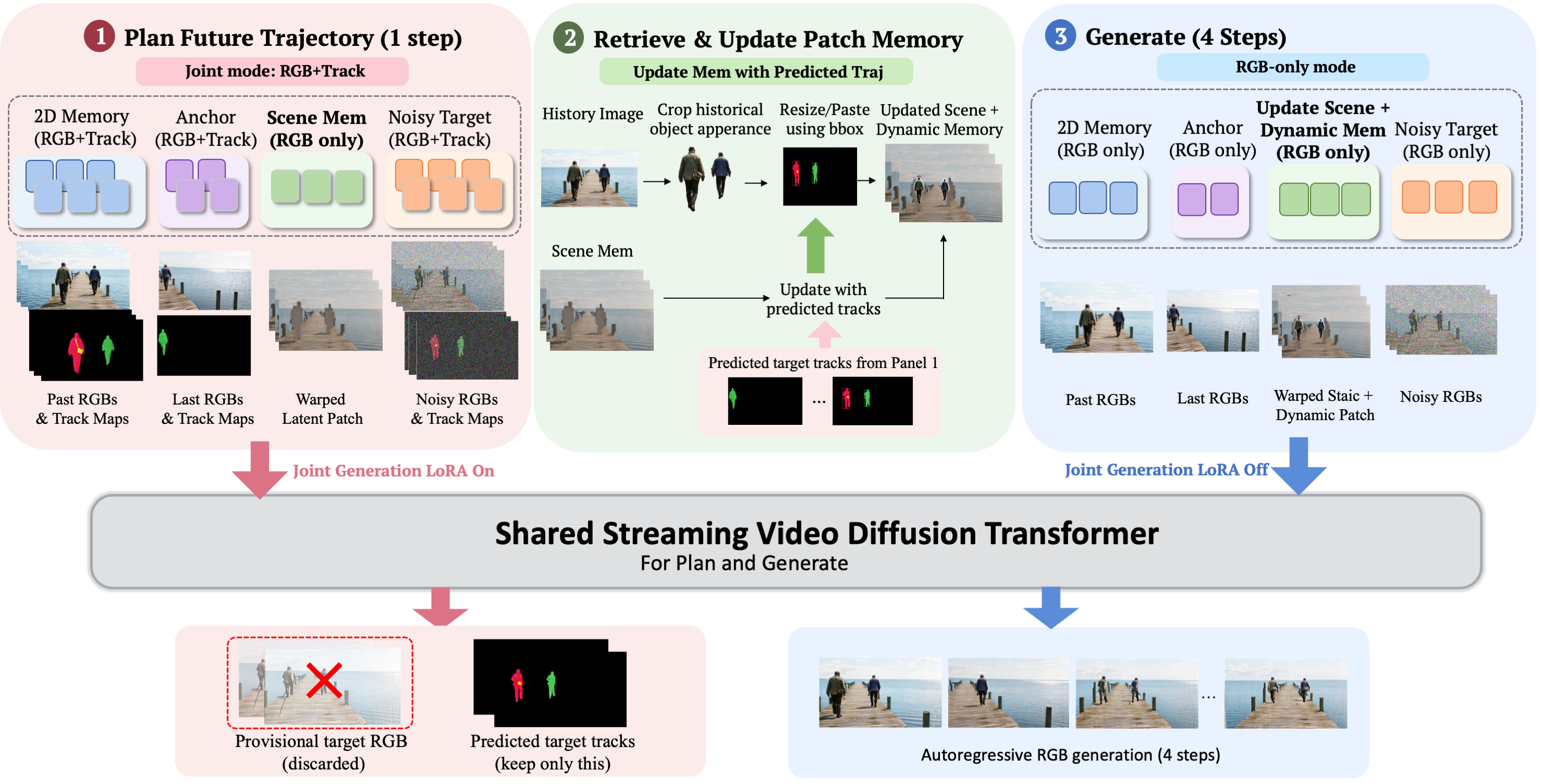}
    \caption{
Overview of MotionCast's plan--retrieve--generate inference.
The \textbf{single denoising step} jointly predicts provisional RGB frames and future
instance trajectories, of which only the trajectories are retained as the
motion plan.
They guide the retrieval and placement of historical object appearance to
update the scene and dynamic memory.
The model then switches to RGB-only mode, using the remaining \textbf{four denoising
steps} to generate the target video conditioned on the updated memory.
Trajectory planning is therefore performed only once per video chunk, with the
same diffusion transformer shared across planning and generation.
}
    \label{fig:overall}
    \vspace{-0.8em}
\end{figure*}

\subsection{Overview}

Long-term world generation requires preserving observed content while reasoning about how dynamic entities evolve. We propose \textbf{MotionCast} (Fig.~\ref{fig:overall}), a unified \emph{plan--retrieve--generate} framework {\color{black} that equips a memory-conditioned RGB video generator with a LoRA adapter for joint RGB--trajectory prediction during planning.} At inference, MotionCast predicts future object trajectories, uses them to update explicit scene and dynamic patch memories, and generates the target video conditioned on the updated memory. {\color{black} Sec.~\ref{sec:memory} presents the decoupled scene and dynamic memory,
Sec.~\ref{sec:rgb_backbone} introduces the memory-conditioned RGB backbone,
Sec.~\ref{sec:joint_modeling} describes its adaptation to joint RGB--trajectory prediction, and
Sec.~\ref{sec:inference} describes the complete plan--retrieve--generate procedure.}

{\color{black} \subsection{Decoupled Scene and Dynamic Memory}}
\label{sec:memory}

MotionCast maintains both a global \emph{2D memory} of historical observations and a coordinate-aligned \emph{patch memory}. The patch memory contains scene and dynamic components because they follow different transition mechanisms: static scene content can be propagated according to camera motion, while dynamic objects additionally require predicted object motion to align their historical appearance.

\subsubsection{Scene Memory}

Following MosaicMem~\cite{yu2026mosaicmem}, we use depth-based patch warping for static scene recall. For target view $t$, we select $K$ historical frames with maximum visible-scene coverage:
\begin{equation}
\mathcal{H}_t
=
\arg\max_{\mathcal{H},\,|\mathcal{H}|=K}
\mathrm{Coverage}(\mathcal{H},t).
\end{equation}
Their latent patches are projected into the target view using camera poses and median patch depth:
\begin{equation}
P_t
=
\mathcal{T}_{h\rightarrow t}
\left(
P_h,\,
\operatorname{Median}_{\mathbf{q}\in P_h} d_h(\mathbf{q})
\right).
\end{equation}
Each latent patch is assigned to the nearest latent grid and we keep the closest patch at overlaps. The resulting static scene memory $\mathbf{M}_t^s$ is provided to the transformer as $\mathbf{X}_{\mathrm{scene}}$.

\subsubsection{Trajectory-Guided Dynamic Memory}
Dynamic objects cannot be aligned by camera motion alone. Given historical track maps, we first match each instance by its persistent identity code and select the historical frame where the instance occupies the largest image area. Its appearance is cropped directly from the RGB frame,
\begin{equation}
h_i^{\ast}
=
\arg\max_{h}
\left|
\mathbf{T}_{h}^{i}
\right|,
\qquad
\mathbf{P}_{i}^{\mathrm{img}}
=
\mathcal{C}
\left(
\mathbf{I}_{h_i^{\ast}},
\mathbf{T}_{h_i^{\ast}}^{i}
\right),
\end{equation}
where $\mathcal{C}$ denotes instance-aware image cropping. The image patch is resized according to the spatial extent of the target track map, encoded by the VAE, and placed at the target instance location,
\begin{equation}
\mathbf{P}_{t,i}
=
\mathcal{E}
\left(
\operatorname{Resize}
\left(
\mathbf{P}_{i}^{\mathrm{img}},
\mathbf{T}_{t}^{i}
\right)
\right),
\end{equation}
where $\mathcal{E}$ denotes VAE encoding. The resulting dynamic patches are directly composited with the scene memory according to the target track maps,
\begin{equation}
\mathbf{M}_{t}
=
\operatorname{Composite}
\left(
\mathbf{M}_{t}^{s},
\left\{
\mathbf{P}_{t,i},\mathbf{T}_{t}^{i}
\right\}_{i}
\right).
\end{equation}

{\color{black} The composed scene and trajectory-guided dynamic memory $\mathbf{M}_t$ is provided to the transformer as $\mathbf{X}_{\mathrm{full}}$.}

{\color{black} \subsection{Memory-Conditioned RGB Backbone}}
\label{sec:rgb_backbone}

{\color{black} We first train an RGB video diffusion backbone conditioned on the scene and dynamic memories described in Sec.~\ref{sec:memory}. During training, we randomly inject dynamic patches into scene memory with probability $0.5$, exposing the generator to both scene-only memory and combined scene--dynamic memory. We train this backbone with an RGB flow-matching objective.}

{\color{black} The transformer input consists of four components: retrieved 2D memory $\mathbf{X}_{\mathrm{ret2D}}$, patch memory $\mathbf{X}_{\mathrm{patch}}$, the latest observed frame as an anchor $\mathbf{X}_{\mathrm{anchor}}$, and the target chunk $\mathbf{X}_{\mathrm{target}}$. During training, $\mathbf{X}_{\mathrm{patch}}$ is either scene memory $\mathbf{X}_{\mathrm{scene}}$ or scene memory composited with dynamic patches $\mathbf{X}_{\mathrm{full}}$, according to the random injection described above.}

{\color{black} \subsection{Joint RGB--Trajectory Adaptation}}
\label{sec:joint_modeling}

{\color{black} Starting from the trained RGB backbone, we train a LoRA adapter for joint RGB and track-map prediction.} RGB frames and track maps are encoded into latent representations using the video VAE and {\color{black} jointly modeled by the video diffusion transformer with the adapter enabled.}

{\color{black} In joint mode,} for the retrieved 2D memory, anchor, and target, RGB and trajectory latents are paired as
\begin{equation}
{\color{black}\mathbf{X}_{i}^{\mathrm{joint}}}
=
[\mathbf{X}_{i}^{\mathrm{rgb}};
 \mathbf{X}_{i}^{\mathrm{traj}}],
\qquad
i\in\{\mathrm{ret2D},\mathrm{anchor},\mathrm{target}\}.
\end{equation}
The four components are then concatenated along the sequence dimension:
\begin{equation}
{\color{black}\mathbf{X}^{\mathrm{joint}}}
=
[{\color{black}\mathbf{X}_{\mathrm{ret2D}}^{\mathrm{joint}}};
 {\color{black}\mathbf{X}_{\mathrm{scene}}};
 {\color{black}\mathbf{X}_{\mathrm{anchor}}^{\mathrm{joint}}};
 {\color{black}\mathbf{X}_{\mathrm{target}}^{\mathrm{joint}}}].
\end{equation}

{\color{black} We optimize the LoRA adapter for joint RGB and trajectory prediction using flow matching.} For each modality $m\in\{\mathrm{rgb},\mathrm{traj}\}$, we interpolate between noise $\mathbf{x}_0^m$ and data $\mathbf{x}_1^m$ and minimize
\begin{equation}
\mathcal{L}_{m}
=
\mathbb{E}_{t,\mathbf{x}_0,\mathbf{x}_1}
\left[
\left\|
\mathbf{v}_{\theta}^{m}(\mathbf{x}_t,t)
-
(\mathbf{x}_1^{m}-\mathbf{x}_0^{m})
\right\|_2^2
\right].
\end{equation}
{\color{black} The objective for training the joint adapter is}
\begin{equation}
\mathcal{L}_{\mathrm{joint}}
=
\mathcal{L}_{\mathrm{rgb}}
+
\lambda_{\mathrm{traj}}\mathcal{L}_{\mathrm{traj}}.
\end{equation}

\paragraph{Positional alignment.}
RGB and track-map tokens corresponding to the same frame share the same
temporal position.
To distinguish the two modalities, we apply a fixed spatial RoPE shift to the
track-map tokens.
Let $\mathbf{p}_{t,x,y}$ denote the spatiotemporal position of an RGB token.
The corresponding track-map token uses
\begin{equation}
    \mathbf{p}^{\mathrm{traj}}_{t,x,y}
    =
    \mathbf{p}_{t,x+\Delta,y},
\end{equation}
where $\Delta$ is a fixed spatial offset.
This preserves temporal correspondence while allowing the transformer to
separate visual and trajectory modalities.

\subsection{Plan--Retrieve--Generate Inference}
\label{sec:inference}

At inference, we switch the same diffusion transformer between \emph{joint}
RGB--trajectory modeling and RGB-only generation, forming a
\emph{plan--retrieve--generate} procedure.
{\color{black} Joint mode enables the LoRA adapter, while direct RGB generation disables it.}

\paragraph{Plan.}
For the first denoising step, we enable the joint mode introduced
in Sec.~\ref{sec:joint_modeling}. The retrieved 2D memory, anchor,
and target contain paired RGB--trajectory tokens, while scene
memory supplies camera-aligned appearance{\color{black}, with $\mathbf{X}_{\mathrm{patch}}=\mathbf{X}_{\mathrm{scene}}$ for this planning pass}:
\begin{equation}
\begin{aligned}
&\bigl(\tilde{\mathbf{I}}_{\mathrm{target}},\hat{\mathbf{T}}_{\mathrm{target}}\bigr) \\
&=
\mathcal{F}_{\theta}\!\left(
\bigl[
\mathbf{X}_{\mathrm{ret2D}}^{\mathrm{joint}};
\mathbf{X}_{\mathrm{scene}};
\mathbf{X}_{\mathrm{anchor}}^{\mathrm{joint}};
\mathbf{X}_{\mathrm{target}}^{\mathrm{joint}}
\bigr], t
\right).
\end{aligned}
\end{equation}

We discard the provisional RGB prediction
$\tilde{\mathbf{I}}_{\mathrm{target}}$ and retain
$\hat{\mathbf{T}}_{\mathrm{target}}$ as the motion plan.
{\color{black} Track maps represent instances as regions of uniform color. Coarse object locations emerge early in denoising, and memory placement requires only approximate instance locations and extents. A single denoising step therefore provides the spatial guidance needed for appearance retrieval.}

\paragraph{Retrieve.}
The predicted trajectories guide retrieval and placement of
historical object appearance following Sec.~\ref{sec:memory}.
The resulting patches are composited with scene
memory to obtain {\color{black} the composed memory $\hat{\mathbf{X}}_{\mathrm{full}}$}.

\paragraph{Generate.}
After updating memory, we {\color{black} disable the LoRA adapter,} remove trajectory tokens and perform
the remaining denoising steps on RGB tokens:
\begin{equation}
\begin{aligned}
&\hat{\mathbf{I}}_{\mathrm{target}} \\
&=
\mathcal{F}_{\theta}\!\left(
\bigl[
\mathbf{X}_{\mathrm{ret2D}}^{\mathrm{rgb}};
{\color{black}\hat{\mathbf{X}}_{\mathrm{full}}};
\mathbf{X}_{\mathrm{anchor}}^{\mathrm{rgb}};
\mathbf{X}_{\mathrm{target}}^{\mathrm{rgb}}
\bigr], t
\right).
\end{aligned}
\end{equation}
Thus, trajectory prediction is performed only once for planning, while the
remaining denoising steps focus on RGB generation conditioned on the
trajectory-updated memory. The generated RGB frames and predicted track maps are
then stored as history for the next chunk.

\subsection{Distillation to Real-Time Generation}
\label{sec:distillation}

To enable interactive world generation, we distill the {\color{black} RGB generation backbone} into a causal few-step streaming generator through
autoregressive initialization and on-policy distillation.
We first adopt teacher-forcing~\cite{zhu2026causalforcing} to train
the {\color{black} RGB backbone} to predict each video chunk from ground-truth historical
contexts under causal attention, adapting the pretrained model
to autoregressive model.
{\color{black} The joint LoRA adapter is then trained on this autoregressive model as described in Sec.~\ref{sec:joint_modeling}.}

We then apply self-gradient forcing~\cite{zhuang2026self} with
distribution matching distillation (DMD)~\cite{yin2024one}.
The student performs autoregressive rollouts conditioned on its
own generated history, reducing the mismatch between training
and inference. Self-gradient forcing allows future generation
losses to supervise historical context representations. {\color{black} Inspired by Longlive-Plug~\cite{yang2026longliveplugonceforalldistillationvideo}, we train only memory-conditioned RGB generation in this stage, as the ability to perform few-step generation can transfer to joint generation. The joint LoRA adapter retains its teacher-forced weights throughout distillation and is reused on the distilled backbone for planning.}
During this stage, we perform
long-tuning with rollouts of 15 chunks, each containing four frames. 
The generator is initialized from the {\color{black} autoregressive checkpoint,}
while both score networks are initialized from the bidirectional
model. The real score network remains frozen, and the fake score
network learns the student distribution to provide the DMD
training signal.

We distill RGB generation into four denoising steps, with randomly
sampled early exits during training. {\color{black} At inference, we enable the teacher-forced LoRA adapter on the distilled RGB backbone for a single joint RGB--trajectory planning step, then disable it for four RGB denoising steps without student classifier-free guidance.}
During causal distillation and inference, we maintain a rolling
KV cache of the most recent 20 video latents, bounding the
per-chunk attention context. Historical appearance remains
accessible through memory retrieval, allowing the model to
reuse earlier observations beyond the cache window.

\section{Experiments}

\subsection{Experimental Setup}

\begin{figure*}[t]
    \centering
    \includegraphics[width=1.0\textwidth]{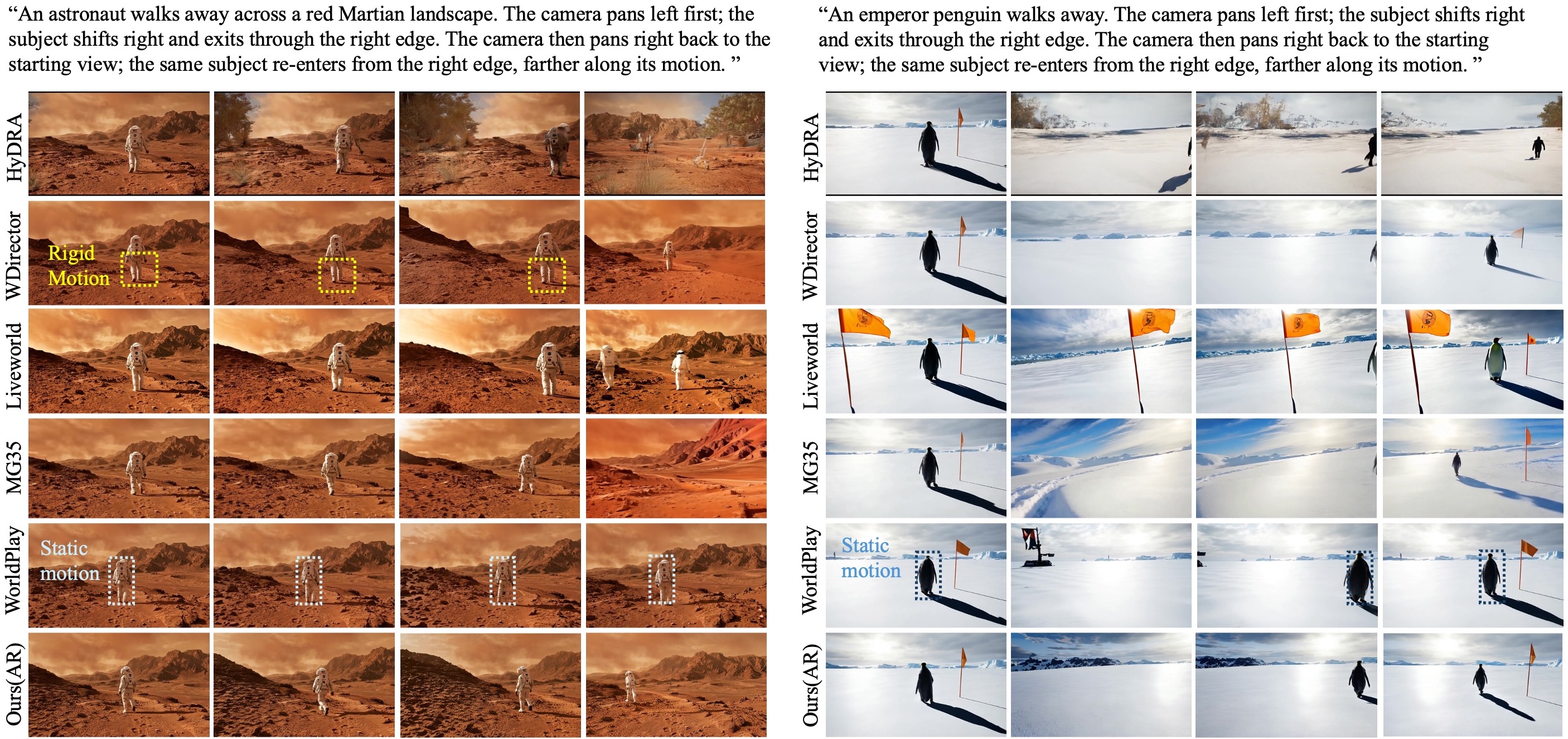}
    \caption{Qualitative comparison.
HyDRA~\citep{chen2026out} suffers from visible artifacts,
WorldDirector~\citep{wang2026worlddirector} produces rigid motion, LiveWorld~\citep{duan2026liveworld} introduces fusion artifacts, and streaming baselines~\citep{qian2026matrix,sun2025worldplay} exhibit scene drift
or conservative dynamics.
MotionCast better preserves dynamic subjects as they leave and re-enter.}
    \label{fig:comparison}

\end{figure*}

\begin{figure}[t]
    \centering
    \includegraphics[width=1.0\linewidth]{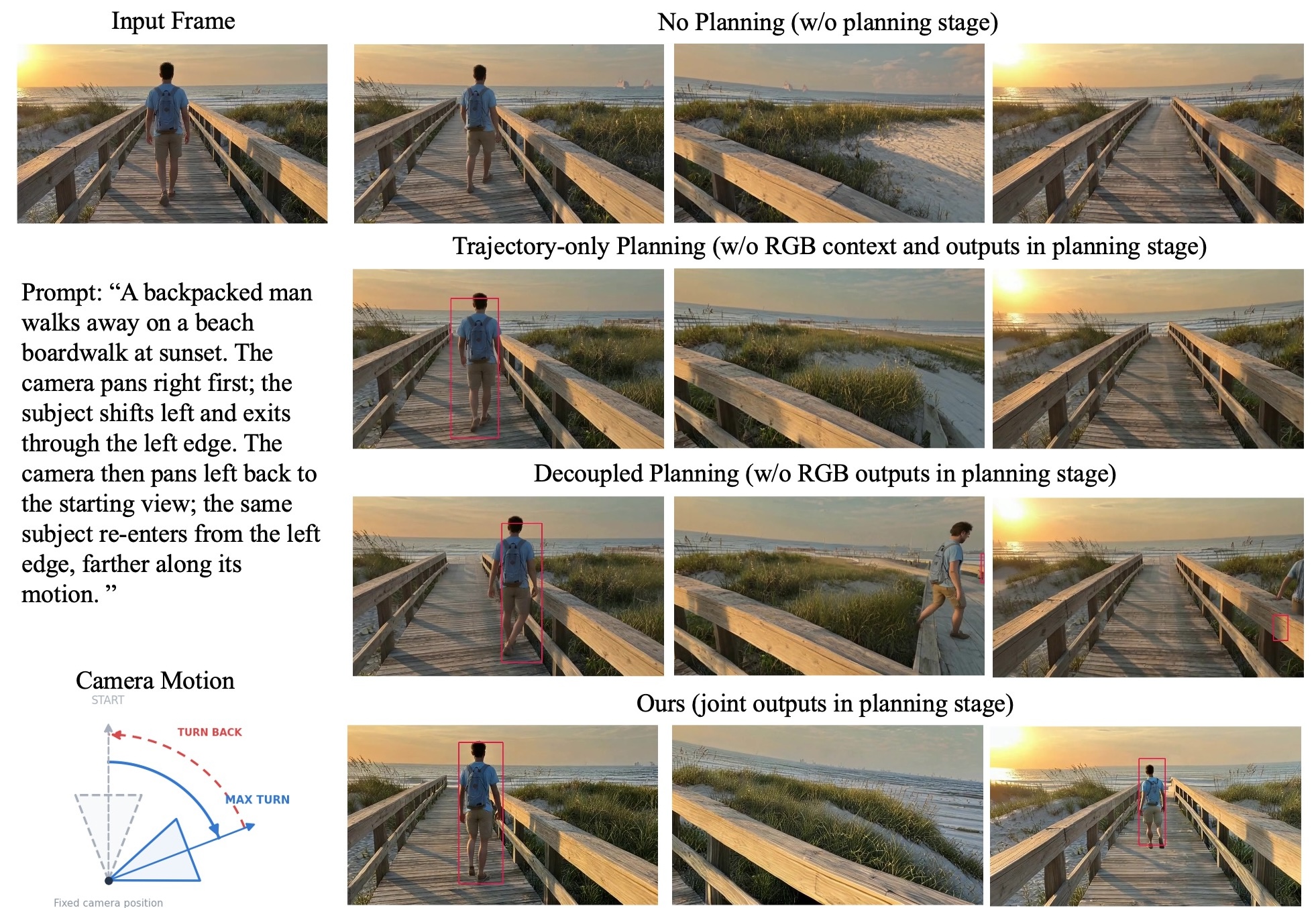}
    \caption{Ablation study on future trajectory planning. Track-only planning lacks visual cues for object orientation and motion,
trajectory-only prediction provides insufficient visual constraints,
and removing planning entirely weakens dynamic-state propagation across chunks.
Joint RGB--trajectory planning produces more coherent motion and more reliable re-entry.}
    \label{fig:abl_plan}

\end{figure}

\paragraph{Training Data.}
We train MotionCast on a mixture of synthetic and real-world videos with diverse
camera motion and dynamic subjects.
Our training set consists of three sources:
(1) 4K Mixamo-based character animation videos, including 2K single-character
and 2K multi-character sequences;
(2) 25K videos from the HyDRA~\citep{chen2026out} training set; and
(3) a 3P dataset containing 20K gameplay videos from EgoCS-400K~\citep{guo2026egocs400k}.
Together, these datasets provide diverse examples of subject motion, 
out-of-view dynamics, and camera-induced scene changes.

\paragraph{Evaluation Benchmarks.}
We evaluate MotionCast on two complementary benchmarks.
First, we use the standard WBench~\citep{ying2026wbench} benchmark, including both first-person (1P)
and third-person (3P) settings, to evaluate general world-generation quality,
camera controllability, and long-horizon consistency.
Second, we construct MBench, a dedicated benchmark for dynamic memory.
Each sequence starts from an image containing single or multiple subjects, while the camera
rotates in place such that subjects naturally leave and later re-enter the field
of view.


\paragraph{Baselines.}
We compare against two types of world models: general interactive models for streaming generation, including WorldPlay~\citep{sun2025worldplay} and Matrix-Game 3.5~\citep{qian2026matrix}, and dynamic-memory models which are bidirectional, including WorldDirector~\citep{wang2026worlddirector}, LiveWorld~\citep{duan2026liveworld}, and HyDRA~\citep{chen2026out}. 


\paragraph{Metrics.}
We report the standard WBench metrics across five dimensions:
\textit{Quality}, \textit{Setting}, \textit{Interaction},
\textit{Consistency}, and \textit{Physical}, together with the overall average score.
For MBench, we use only the VQA-based evaluation protocol~\citep{chen2026memobench}
and report four dimensions: \textit{Instruction Following}, \textit{Identity},
\textit{Background}, and \textit{Number}. These assess whether the generated
sequence follows the prompt, preserves subject identity and background appearance,
and maintains the correct number of subjects after they leave and re-enter the view.
We focus MBench on these memory-related properties; physical plausibility and
interaction quality are not its primary evaluation targets and are instead
covered by the standard WBench metrics.

\subsection{Qualitative Comparison}

Fig.~\ref{fig:comparison} further compares the models on the cases where subjects leave the current view and must continue evolving before reappearing. HyDRA~\cite{chen2026out}, which is designed to condition on a long historical context, degrades noticeably in our image-to-video initialization and produces visible artifacts. WorldDirector~\cite{wang2026worlddirector} can plan object motion with an external LLM, but the resulting trajectories are often overly rigid and resemble simple translation rather than articulated motion, as illustrated by the astronaut's feet. Its external API-based planning also introduces more than 10\,s of latency before video generation. LiveWorld~\cite{duan2026liveworld} separately evolves videos under dynamic and static camera settings to preserve both scene structure and object dynamics. This multi-branch generation substantially increases inference cost, while inconsistencies between the independently generated views can introduce visible artifacts, e.g. another astronaut.

Streaming baselines exhibit a different failure mode. Matrix-Game 3.5~\cite{qian2026matrix} shows pronounced scene drift over long horizons and can fail to maintain dynamic entities, e.g., the astronaut disappears instead of continuing its motion. WorldPlay~\cite{sun2025worldplay}, while providing stable streaming generation, tends to produce overly conservative dynamics, with subjects such as the astronaut and penguin remaining nearly static. In contrast, MotionCast plans future trajectories and retrieves dynamic appearance before RGB generation, improving subject re-entry by placing retrieved appearance at predicted target-view locations.

\subsection{Quantitative Comparison}

Table~\ref{tab:quantitative} compares the models on MBench and WBench.
Our 5B streaming MotionCast achieves the highest overall score
among the evaluated methods on both benchmarks, reaching 96.53
on MBench and 75.96 on WBench.
On MBench, it leads in identity, background, and number preservation,
demonstrating its ability to recover scene appearance and preserve
dynamic subjects across camera revisits.
On WBench, it achieves the highest scores in quality, interaction,
consistency, and physical plausibility, supporting its broader
world-generation capabilities.

MotionCast scores lower than the best-performing bidirectional
methods on MBench's Instruction Following and WBench's Setting
metrics, both of which assess adherence to textual conditions.
This may reflect reduced text responsiveness after few-step
distillation for streaming generation.
MotionCast combines strong subject preservation and
world-generation performance in causal streaming generation.

\begin{figure}[t]
    \centering
    \includegraphics[width=1.0\linewidth]{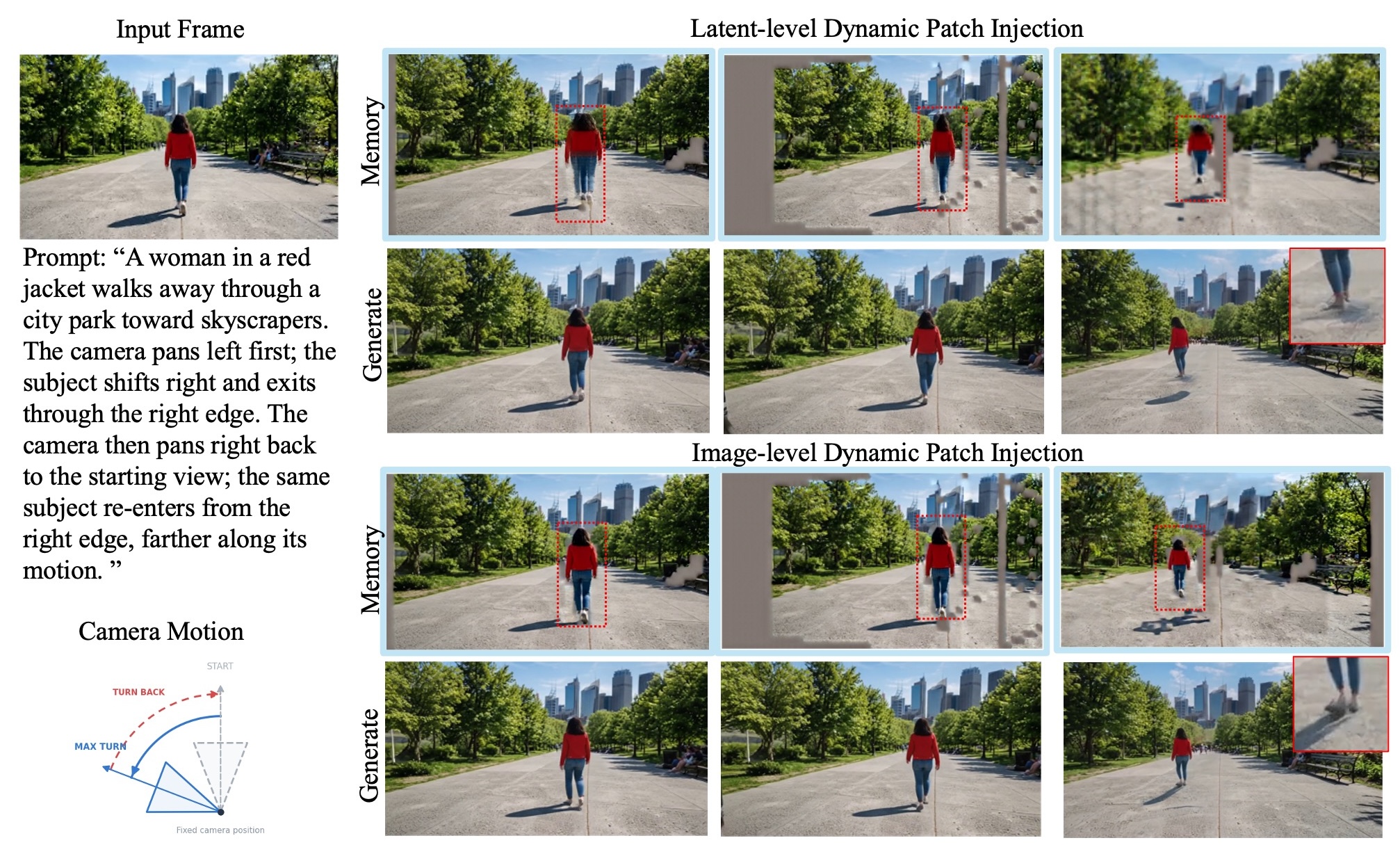}
    \caption{Ablation study on dynamic memory injection.
Directly resizing latent patches introduces visible structural distortions,
especially around fine-grained regions, whereas ours image-space transformation
followed by VAE encoding better preserves object appearance and geometry.}
    \label{fig:abl_inj}

\end{figure}

\begin{table*}[t]
\centering
\caption{Quantitative comparison on MBench and WBench~\cite{ying2026wbench} (higher is better). MBench is evaluated with VQA-based metrics, while WBench reports its standard dimensions. AR and BI denote streaming and bidirectional models, respectively. Best results are in bold.}
\label{tab:quantitative}
\scriptsize
\renewcommand{\arraystretch}{1.05}
\setlength{\tabcolsep}{3.2pt}

\begin{tabular}{l|ccccc|cccccc}
\toprule
& \multicolumn{5}{c|}{\textbf{MBench (VQA)}}
& \multicolumn{6}{c}{\textbf{WBench~\citep{ying2026wbench}}} \\
\cmidrule(lr){2-6}
\cmidrule(lr){7-12}

Method
& Avg.
& Instruction
& Identity
& Background
& Number
& Avg.
& Quality
& Setting
& Interact.
& Consist.
& Physical \\
\midrule

\multicolumn{12}{l}{\textbf{Bidirectional (BI)}} \\

HyDRA [1.3B, BI]
& 3.42 & 2.04 & 0.93 & 0.00 & 10.71
& 50.64 & 61.20 & 43.60 & 46.60 & 72.80 & 29.00 \\

LiveWorld [14B, BI]
& 78.64 & 82.65 & 87.04 & 91.30 & 53.57
& 70.96 & 72.60 & \textbf{74.00} & 70.20 & 81.00 & 57.00 \\

WorldDirector [14B, BI]
& 89.15 & \textbf{92.86} & 94.44 & 80.00 & 89.29
& 69.68 & 69.00 & 63.60 & 72.80 & 87.00 & 56.00 \\

\midrule
\multicolumn{12}{l}{\textbf{Autoregressive / Streaming (AR)}} \\

MatrixGame-3.5 [5B, AR]
& 73.61 & 85.71 & 91.67 & 29.57 & 87.50
& 68.32 & 70.60 & 65.00 & 66.60 & 79.00 & 60.40 \\

WorldPlay [8B, AR]
& 90.15 & 75.51 & 99.07 & 89.57 & 96.43
& 73.44 & 71.40 & 65.20 & 74.00 & 87.20 & 69.40 \\

\textbf{Ours [5B, AR]}
& \textbf{96.53} & 88.78 & \textbf{100.00} & \textbf{99.13} & \textbf{98.21}
& \textbf{75.96} & \textbf{74.20} & 65.20 & \textbf{77.60} & \textbf{89.80} & \textbf{73.00} \\

\bottomrule
\end{tabular}
\end{table*}

\begin{table*}[t]
\centering
\caption{Ablation study on MBench and WBench~\citep{ying2026wbench} (higher is better). Each variant modifies one component of our 5B streaming model (AR). MBench uses VQA-based metrics, while WBench evaluates standard world-generation dimensions. Best results are in bold.}
\label{tab:ablation}
\scriptsize
\renewcommand{\arraystretch}{1.05}
\setlength{\tabcolsep}{3.2pt}

\begin{tabular}{l|ccccc|cccccc}
\toprule
& \multicolumn{5}{c|}{\textbf{MBench (VQA)}}
& \multicolumn{6}{c}{\textbf{WBench~\citep{ying2026wbench}}} \\
\cmidrule(lr){2-6}
\cmidrule(lr){7-12}

Method
& Avg.
& Instruction
& Identity
& Background
& Number
& Avg.
& Quality
& Setting
& Interact.
& Consist.
& Physical \\
\midrule

No Planning
& 81.25 & 78.12 & 93.75 & 81.54 & 71.58
& 75.48 & \textbf{74.80} & 64.80 & 76.80 & 89.00 & 72.00 \\

Trajectory-only Planning
& 83.10 & 67.35 & 95.37 & 98.26 & 71.43
& 75.80 & 74.00 & 64.40 & 77.20 & 89.60 & \textbf{73.80} \\

Decoupled Planning
& 82.20 & 67.35 & 94.44 & \textbf{99.13} & 67.86
& 75.72 & 73.80 & \textbf{65.60} & 77.40 & 89.60 & 72.20 \\

Latent-level DynPat Injection
& 92.15 & 84.69 & 99.07 & \textbf{99.13} & 85.71
& 75.88 & 74.60 & 65.00 & 77.20 & 89.40 & 73.20 \\

\midrule

\textbf{Ours [5B, AR]}
& \textbf{96.53} & \textbf{88.78} & \textbf{100.00} & \textbf{99.13} & \textbf{98.21}
& \textbf{75.96} & 74.20 & 65.20 & \textbf{77.60} & \textbf{89.80} & 73.00 \\

\bottomrule
\end{tabular}
\end{table*}

\begin{figure}[t]
    \centering
    \includegraphics[width=1.0\linewidth]{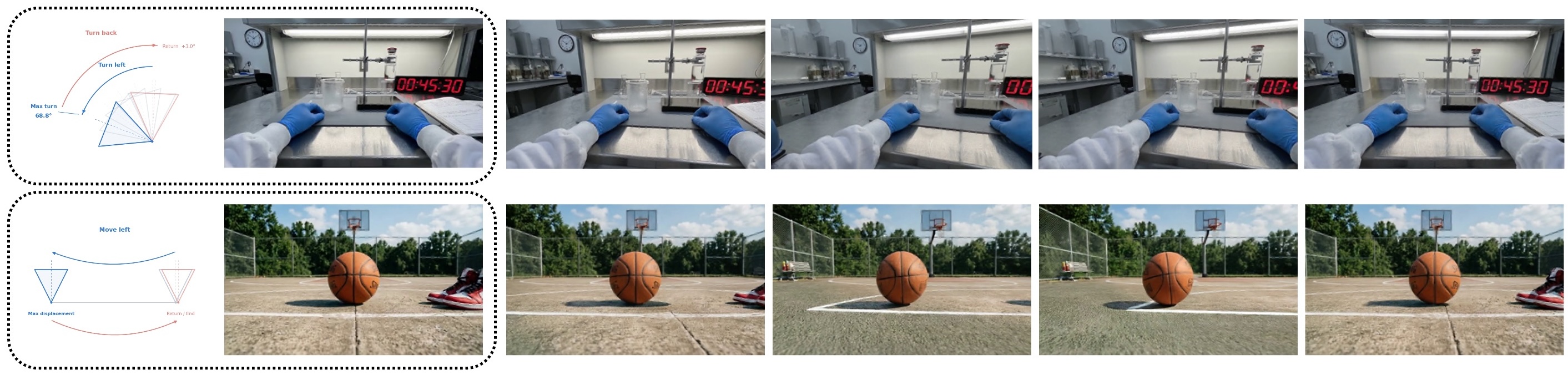}
    \caption{
Limitations of MotionCast.
\textbf{Top:} trajectories model only spatial evolution, without an notion of time.
\textbf{Bottom:} trajectories lack explicit physical constraints (e.g., a non-rolling ball).
}
    \label{fig:limitation}

\end{figure}

\subsection{Ablation Study}

\paragraph{Future Trajectory Planning.}
We compare the training configurations in
Table~\ref{tab:ablation} and Fig.~\ref{fig:abl_plan}.
All variants undergo distillation and are evaluated as
few-step causal generators.
\emph{No Planning} is trained to generate future RGB frames
without trajectory prediction.
We construct two composite variants by pairing the No Planning
RGB generator with separately trained planning variants of
MotionCast.
In \emph{Trajectory-only Planning}, the planner is trained
to predict future tracks from historical tracks.
In \emph{Decoupled Planning}, the planner is trained to predict
future tracks from historical RGB frames and tracks.
Both planners predict tracks only.
Our full model jointly learns to predict future RGB frames
and tracks from historical RGB frames and tracks, enabling
the same model to perform both planning and RGB generation.

As shown in Fig.~\ref{fig:abl_plan}, without planning, the
boardwalk is recovered when the camera returns, but the man
disappears, consistent with strong static background cues
dominating generation.
Trajectory-only planning also loses the man, while decoupled
planning directs him off the boardwalk and fails to bring him
back into view as expected.
Neither variant jointly models future RGB frames and tracks,
leaving trajectory predictions weakly constrained by the
visual scene to be generated.
Our joint model keeps the man walking along the boardwalk
and recovers him farther along his path when the camera returns.
This improvement is reflected in the Number score of 98.21,
compared with 71.58 without planning, 71.43 with trajectory-only
planning, and 67.86 with decoupled planning
(Table~\ref{tab:ablation}).
WBench scores remain close across variants, which we attribute
to its many third-person characters staying near the image
center, where predicting a central location already provides
adequate spatial guidance and places less demand on motion
planning.

\paragraph{Feature Injection.}
We ablate where historical object appearance is resized
before placement at the predicted location.
The latent-level variant directly resizes encoded object
patches, while our image-level design resizes the RGB crops
to the predicted extent before VAE encoding.
As shown in Fig.~\ref{fig:abl_inj}, latent-level resizing
distorts the woman's legs and feet in the memory patches,
and the generated frames exhibit corresponding artifacts.
This suggests that directly resampling compressed latent
features can disrupt fine-grained structure, weakening the
appearance guidance provided to the generator.
Resizing in image space allows the VAE to encode the object
at its target scale, producing clearer memory patches and
better-preserved leg and foot structure in the generated video.
On MBench, this improves the average score from 92.15 to 96.53
and the Number score from 85.71 to 98.21
(Table~\ref{tab:ablation}).

{\color{black} \subsection{Streaming Runtime}
On four NVIDIA H20 GPUs with sequence parallelism, MotionCast generates video at a full output resolution of $832\times480$ at around 11 FPS using one joint planning step and four RGB denoising steps per chunk, including latent-to-RGB decoding with the MG3.0 LightVAE v2 decoder~\cite{wang2026matrix}. For each chunk, we construct static scene memory using depth estimates produced by Depth-Anything V3~\cite{lin2025depth} from four latent frames earlier. This temporal offset allows depth estimation to be completed before the estimates are used, so chunk generation can proceed without waiting for these computations. 

We also maintain segmentation masks of dynamic objects extracted by SAM2~\cite{ravi2024sam} from the RGB prediction and refresh the historical track maps of joint generation after each generation window (12 latent frames). The resulting masks replace the corresponding track predictions from the one-step joint model, so subsequent planning uses tracks better aligned with the generated video. Both depth estimation and SAM2 segmentation run at half resolution ($416\times240$).}

\section{Conclusion and Limitations}

We presented \textbf{MotionCast}, a plan--retrieve--generate framework for
long-horizon streaming world modeling with explicit dynamic memory.
MotionCast jointly models RGB videos and instance-level trajectories, first
forecasting future object motion and then using the predicted trajectories to
retrieve and align historical appearance before RGB generation.
By decoupling static scene memory from trajectory-guided dynamic memory, the
model can preserve previously observed content while allowing dynamic entities
to continue evolving outside the current view.
We further distill MotionCast into a causal few-step generator that updates
memory and produces each video chunk online from generated history. This
enables real-time interaction with dynamic memory, whereas the compared
dynamic-memory methods rely on bidirectional generation. Experiments
demonstrate improved consistency in scene revisitation and out-of-view
dynamic evolutions.

MotionCast still has two main limitations, as illustrated in
Fig.~\ref{fig:limitation}.
First, our trajectory representation primarily models \emph{spatial motion},
but does not explicitly capture temporal evolution beyond object displacement.
For example, after the camera turns away and later returns, the digital clock
may retain its previous reading rather than advancing with elapsed time.
Second, the predicted trajectories are not explicitly constrained by physical
dynamics. For objects whose future states depend on velocity, inertia, gravity,
or interactions, the model may preserve their appearance and continuity but
fail to evolve them according to physically plausible dynamics, as shown by
the basketball example.
Future work could extend dynamic memory from spatial trajectories toward richer
time-aware state representations and physics-grounded world evolution.

{
    \small
    \bibliographystyle{ieeenat_fullname}
    \bibliography{main}

@inproceedings{li2025vmem,
  title={Vmem: Consistent interactive video scene generation with surfel-indexed view memory},
  author={Li, Runjia and Torr, Philip and Vedaldi, Andrea and Jakab, Tomas},
  booktitle={Proceedings of the IEEE/CVF International Conference on Computer Vision},
  pages={25690--25699},
  year={2025}
}

@article{duan2026liveworld,
  title={Liveworld: Simulating out-of-sight dynamics in generative video world models},
  author={Duan, Zicheng and Xia, Jiatong and Zhang, Zeyu and Zhang, Wenbo and Zhou, Gengze and Gou, Chenhui and He, Yefei and Chen, Feng and Zhang, Xinyu and Liu, Lingqiao},
  journal={arXiv preprint arXiv:2603.07145},
  year={2026}
}

@article{huang2025memory,
  title={Memory forcing: Spatio-temporal memory for consistent scene generation on minecraft},
  author={Huang, Junchao and Hu, Xinting and Han, Boyao and Shi, Shaoshuai and Tian, Zhuotao and He, Tianyu and Jiang, Li},
  journal={arXiv preprint arXiv:2510.03198},
  year={2025}
}

@article{xiao2026worldmem,
  title={Worldmem: Long-term consistent world simulation with memory},
  author={Xiao, Zeqi and Lan, Yushi and Zhou, Yifan and Ouyang, Wenqi and Yang, Shuai and Zeng, Yanhong and Pan, Xingang},
  journal={Advances in Neural Information Processing Systems},
  volume={38},
  pages={49632--49652},
  year={2026}
}

@article{sun2025worldplay,
  title={Worldplay: Towards long-term geometric consistency for real-time interactive world modeling},
  author={Sun, Wenqiang and Zhang, Haiyu and Wang, Haoyuan and Wu, Junta and Wang, Zehan and Wang, Zhenwei and Wang, Yunhong and Zhang, Jun and Wang, Tengfei and Guo, Chunchao},
  journal={arXiv preprint arXiv:2512.14614},
  year={2025}
}

@inproceedings{yu2025context,
  title={Context as memory: Scene-consistent interactive long video generation with memory retrieval},
  author={Yu, Jiwen and Bai, Jianhong and Qin, Yiran and Liu, Quande and Wang, Xintao and Wan, Pengfei and Zhang, Di and Liu, Xihui},
  booktitle={Proceedings of the SIGGRAPH Asia 2025 Conference Papers},
  pages={1--11},
  year={2025}
}

@article{wang2026matrix,
  title={Matrix-game 3.0: Real-time and streaming interactive world model with long-horizon memory},
  author={Wang, Zile and Liu, Zexiang and Li, Jiaxing and Huang, Kaichen and Xu, Baixin and Kang, Fei and An, Mengyin and Wang, Peiyu and Jiang, Biao and Wei, Yichen and others},
  journal={arXiv preprint arXiv:2604.08995},
  year={2026}
}

@article{wang2026latent,
  title={Latent Spatial Memory for Video World Models},
  author={Wang, Weijie and Zhao, Haoyu and Yang, Yifan and Chen, Feng and Zhang, Zeyu and He, Yefei and Duan, Zicheng and Chen, Donny Y and Yang, Yuqing and Zhuang, Bohan},
  journal={arXiv preprint arXiv:2606.09828},
  year={2026}
}

@article{yu2026mosaicmem,
  title={Mosaicmem: Hybrid spatial memory for controllable video world models},
  author={Yu, Wei and Qian, Runjia and Li, Yumeng and Wang, Liquan and Yin, Songheng and Anthony, Dennis and Ye, Yang and Li, Yidi and Wan, Weiwei and Garg, Animesh and others},
  journal={arXiv preprint arXiv:2603.17117},
  year={2026}
}

@article{yi2025deep,
  title={Deep forcing: Training-free long video generation with deep sink and participative compression},
  author={Yi, Jung and Jang, Wooseok and Cho, Paul Hyunbin and Nam, Jisu and Yoon, Heeji and Kim, Seungryong},
  journal={arXiv preprint arXiv:2512.05081},
  year={2025}
}

@article{yi2026worldkv,
title={WorldKV: Efficient World Memory with World Retrieval and Compression},
author={Yi, Jung and Kim, Minjae and Cho, Paul Hyunbin and Jang, Wooseok and Yun, Sangdoo and Kim, Seungryong},
journal={arXiv preprint arXiv:2605.22718},
year={2026}
}

@article{nam2026worldcam,
  title={Worldcam: Interactive autoregressive 3d gaming worlds with camera pose as a unifying geometric representation},
  author={Nam, Jisu and Hong, Yicong and Huang, Chun-Hao Paul and Liu, Feng and Lee, JoungBin and Kim, Jiyoung and Jin, Siyoon and Lee, Yunsung and Jung, Jaeyoon and Choi, Suhwan and others},
  journal={arXiv preprint arXiv:2603.16871},
  year={2026}
}

@article{oshima2025worldpack,
  title={Worldpack: Compressed memory improves spatial consistency in video world modeling},
  author={Oshima, Yuta and Iwasawa, Yusuke and Suzuki, Masahiro and Matsuo, Yutaka and Furuta, Hiroki},
  journal={arXiv preprint arXiv:2512.02473},
  year={2025}
}

@article{hong2025relic,
  title={Relic: Interactive video world model with long-horizon memory},
  author={Hong, Yicong and Mei, Yiqun and Ge, Chongjian and Xu, Yiran and Zhou, Yang and Bi, Sai and Hold-Geoffroy, Yannick and Roberts, Mike and Fisher, Matthew and Shechtman, Eli and others},
  journal={arXiv preprint arXiv:2512.04040},
  year={2025}
}

@article{wu2025pack,
  title={Pack and force your memory: Long-form and consistent video generation},
  author={Wu, Xiaofei and Zhang, Guozhen and Xu, Zhiyong and Zhou, Yuan and Lu, Qinglin and He, Xuming},
  journal={arXiv preprint arXiv:2510.01784},
  year={2025}
}

@article{zhang2025tinyhistory,
  title={TinyHistory: Lightweight Video History Embeddings via Two-Stage Context Learning},
  author={Zhang, Lvmin and Cai, Shengqu and Li, Muyang and Zeng, Chong and Lu, Beijia and Rao, Anyi and Han, Song and Wetzstein, Gordon and Agrawala, Maneesh},
  journal={arXiv preprint arXiv:2512.23851},
  year={2025}
}

@article{yu2026memlearner,
  title={MemLearner: Learning to Query Context memory for Video World Models},
  author={Yu, Jiwen and Gao, Jianxiong and Bai, Jianhong and Qin, Yiran and Huang, Kaiyi and Liu, Quande and Wang, Xintao and Wan, Pengfei and Gai, Kun and Liu, Xihui},
  journal={arXiv preprint arXiv:2606.31734},
  year={2026}
}

@article{tu2026stream,
  title={Stream-T1: Test-Time Scaling for Streaming Video Generation},
  author={Tu, Yijing and Wu, Shaojin and Huang, Mengqi and Wang, Wenchuan and Wang, Yuxin and Liu, Chunxiao and Mao, Zhendong},
  journal={arXiv preprint arXiv:2605.04461},
  year={2026}
}

@article{meng2026tethercache,
  title={TetherCache: Stabilizing Autoregressive Long-Form Video Generation with Gated Recall and Trusted Alignment},
  author={Meng, Yu and Luo, Xiangyang and Li, Letian and Jiang, Wenyuan and Gao, Chen and Chen, Xinlei and Li, Yong and Zhang, Xiao-Ping},
  journal={arXiv preprint arXiv:2606.13035},
  year={2026}
}

@article{king2026echo,
  title={Echo-Memory: A Controlled Study of Memory in Action World Models},
  author={King, Wayne and Xue, Zeyue and Bian, Yuxuan and Huang, Jie and Li, Haoran and Li, Yaowei and Su, Yaofeng and Li, Yuming and Wang, Haoyu and Zhang, Shiyi and others},
  journal={arXiv preprint arXiv:2606.09803},
  year={2026}
}

@article{wang2025evoworld,
  title={Evoworld: Evolving panoramic world generation with explicit 3d memory},
  author={Wang, Jiahao and Ye, Luoxin and Lu, TaiMing and Xiao, Junfei and Zhang, Jiahan and Guo, Yuxiang and Liu, Xijun and Chellappa, Rama and Peng, Cheng and Yuille, Alan and others},
  journal={arXiv preprint arXiv:2510.01183},
  year={2025}
}

@article{wang2026anchorweave,
  title={Anchorweave: World-consistent video generation with retrieved local spatial memories},
  author={Wang, Zun and Lin, Han and Yoon, Jaehong and Cho, Jaemin and Zhang, Yue and Bansal, Mohit},
  journal={arXiv preprint arXiv:2602.14941},
  year={2026}
}

@article{qian2026matrix,
  title={Matrix-Game 3.5: Enhancing Real-Time Streaming Interactive World Models with Patch Memory},
  author={Qian, Runjia and Wang, Zile and Zhang, Jihai and Zou, Kai and Yu, Wei and Li, Jiaxing and Liu, Zexiang and Li, Yaokun and Kang, Fei and Huang, Kaichen and others},
  journal={arXiv preprint arXiv:2608.29910},
  year={2026}
}

@article{wei2026geometry,
  title={Geometry-Aware Implicit Memory for Video World Models},
  author={Wei, Zhengxuan and Guo, Xu and Li, Xinghui and Xiang, Xunzhi and Wei, Min and Zhu, Yiran and Wang, Qiulin and Wang, Xintao and Wan, Pengfei and Hou, Xiangwang and others},
  journal={arXiv preprint arXiv:2606.02436},
  year={2026}
}

@article{zhang2026worldstereo,
  title={WorldStereo: Bridging Camera-Guided Video Generation and Scene Reconstruction via 3D Geometric Memories},
  author={Zhang, Yisu and Cao, Chenjie and Wang, Tengfei and Zuo, Xuhui and Wu, Junta and Zhu, Jianke and Guo, Chunchao},
  journal={arXiv preprint arXiv:2603.02049},
  year={2026}
}

@article{chen2026robust,
  title={Robust Dreamer: Deviation-Aware Latent Gaussian Memory for Action-Controlled AR Video Generation},
  author={Chen, Hanlin and Wei, Jiaxin and Song, Xibin and Wang, Yifu and Wang, Steve and Li, Hongdong and Ji, Pan and Lee, Gim Hee},
  journal={arXiv preprint arXiv:2605.30855},
  year={2026}
}

@article{ma2026closing,
  title={Closing the Loop: Training-Free Revisit Consistency for Autoregressive Generative Rendering},
  author={Ma, Wenchao and Liu, Changran and Huang, Sharon X and Jiang, Haomiao},
  journal={arXiv preprint arXiv:2607.21848},
  year={2026}
}

@article{chen2026out,
  title={Out of sight but not out of mind: Hybrid memory for dynamic video world models},
  author={Chen, Kaijin and Liang, Dingkang and Zhou, Xin and Ding, Yikang and Liu, Xiaoqiang and Wan, Pengfei and Bai, Xiang},
  journal={arXiv preprint arXiv:2603.25716},
  year={2026}
}

@article{wang2026worlddirector,
  title={WorldDirector: Building Controllable World Simulators with Persistent Dynamic Memory},
  author={Wang, Hanlin and Ouyang, Hao and Wang, Qiuyu and Wang, Wen and Bai, Qingyan and Cheng, Ka Leong and Yu, Yue and Li, Yixuan and Meng, Yihao and Liu, Zichen and others},
  journal={arXiv preprint arXiv:2607.02517},
  year={2026}
}

@article{lillemark2026flow,
  title={Flow Equivariant World Models: Memory for Partially Observed Dynamic Environments},
  author={Lillemark, Hansen Jin and Huang, Benhao and Zhan, Fangneng and Du, Yilun and Keller, Thomas Anderson},
  journal={arXiv preprint arXiv:2601.01075},
  year={2026}
}

@article{lingbot-world,
      title={Advancing Open-source World Models}, 
      author={Robbyant Team and Zelin Gao and Qiuyu Wang and Yanhong Zeng and Jiapeng Zhu and Ka Leong Cheng and Yixuan Li and Hanlin Wang and Yinghao Xu and Shuailei Ma and Yihang Chen and Jie Liu and Yansong Cheng and Yao Yao and Jiayi Zhu and Yihao Meng and Kecheng Zheng and Qingyan Bai and Jingye Chen and Zehong Shen and Yue Yu and Xing Zhu and Yujun Shen and Hao Ouyang},
      journal={arXiv preprint arXiv:2601.20540},
      year={2026}
}

@inproceedings{yin2024one,
  title={One-step diffusion with distribution matching distillation},
  author={Yin, Tianwei and Gharbi, Micha{\"e}l and Zhang, Richard and Shechtman, Eli and Durand, Fredo and Freeman, William T and Park, Taesung},
  booktitle={2024 IEEE/CVF Conference on Computer Vision and Pattern Recognition (CVPR)},
  pages={6613--6623},
  year={2024},
  organization={IEEE}
}

@article{zhuang2026self,
  title={Self Gradient Forcing: Native Long Video Extrapolation},
  author={Zhuang, Junhao and Zhang, Shiyi and Bian, Yuxuan and Li, Yaowei and Luo, Yawen and Liu, Yijun and Jin, Weiyang and Zhang, Songchun and He, Xianglong and Zhang, Xuying and others},
  journal={arXiv preprint arXiv:2607.20368},
  year={2026}
}

@misc{zhu2026causalforcing,
  title={Causal Forcing: Autoregressive Diffusion Distillation Done Right for High-Quality Real-Time Interactive Video Generation},
  author={Hongzhou Zhu and Min Zhao and Guande He and Hang Su and Chongxuan Li and Jun Zhu},
  year={2026},
  eprint={2602.02214},
  archivePrefix={arXiv},
  primaryClass={cs.CV}
}

@inproceedings{chen2026memobench,
  title={Memobench: Benchmarking world modeling in dynamically changing environments},
  author={Chen, Haoyu and Zhou, Kaichen and Hua, Hang and Zhang, Kaile and Qian, Jingwen and Ma, Wufei and Chen, Haonan and Liu, Chunjiang and Zhao, Yizhou and Wang, Xiaoyuan and others},
  booktitle={European Conference on Computer Vision},
  pages={658--676},
  year={2026},
  organization={Springer}
}

@article{lin2025depth,
  title={Depth anything 3: Recovering the visual space from any views},
  author={Lin, Haotong and Chen, Sili and Liew, Junhao and Chen, Donny Y and Li, Zhenyu and Shi, Guang and Feng, Jiashi and Kang, Bingyi},
  journal={arXiv preprint arXiv:2511.10647},
  year={2025}
}

@article{ravi2024sam,
  title={Sam 2: Segment anything in images and videos},
  author={Ravi, Nikhila and Gabeur, Valentin and Hu, Yuan-Ting and Hu, Ronghang and Ryali, Chaitanya and Ma, Tengyu and Khedr, Haitham and R{\"a}dle, Roman and Rolland, Chloe and Gustafson, Laura and others},
  journal={arXiv preprint arXiv:2408.00714},
  year={2024}
}

@article{ying2026wbench,
  title={Wbench: A comprehensive multi-turn benchmark for interactive video world model evaluation},
  author={Ying, Kaining and Hu, Hengrui and Ren, Siyu and Li, Jiamu and Chen, Fengjiao and Wang, Ziwen and Cao, Xuezhi and Cai, Xunliang and Ding, Henghui},
  journal={arXiv preprint arXiv:2605.25874},
  year={2026}
}

@misc{guo2026egocs400k,
  title={EgoCS-400K: An Egocentric Gameplay Dataset for World Models},
  author={Guo, Rongjin and Liang, Dong and Liu, Yuhao and Liu, Fang and Huang, Tianyu and Hancke, Gerhard P. and Lau, Rynson W. H.},
  year={2026},
  note={Project page: https://EgoCS-400K.github.io}
}

@misc{yang2026longliveplugonceforalldistillationvideo,
  title={LongLive-Plug: Once-for-All Distillation for Video Generation},
  author={Shuai Yang and Luozhou Wang and Wei Huang and ZhiFei Chen and Bohan Zhang and Xiao Fu and Qianli Ma and Chen-Hsuan Lin and Weian Mao and Bryan Chu and Song Han and Yukang Chen},
  year={2026},
  eprint={2609.38154},
  archivePrefix={arXiv},
  primaryClass={cs.CV},
  url={https://arxiv.org/abs/2609.38154},
}
}

\end{document}